\documentclass[letterpaper]{article} 
\usepackage{aaai2027}  
\usepackage[hyphens]{url}  
\usepackage{graphicx} 
\usepackage{natbib}  
\usepackage{caption} 
\usepackage{algorithm}
\usepackage{algorithmic}

\usepackage{newfloat}
\usepackage{listings}
\DeclareCaptionStyle{ruled}{labelfont=normalfont,labelsep=colon,strut=off} 
\floatstyle{ruled}
\newfloat{listing}{tb}{lst}{}
\floatname{listing}{Listing}

\usepackage{booktabs}
\usepackage{amsmath}
\usepackage{amssymb}
\usepackage{multirow}
\usepackage[table]{xcolor}
\usepackage{pifont}
\definecolor{MainRule}{RGB}{65,65,65}
\definecolor{GroupRule}{RGB}{115,115,115}
\definecolor{InnerRule}{RGB}{175,175,175}
\definecolor{VerticalRule}{RGB}{155,155,155}
\definecolor{DeltaBlue}{RGB}{65,105,200}

\newcommand{\foncacc}[2]{%
  {\fontsize{10}{10}\selectfont #1}%
  \kern0.02em%
  \raisebox{0.20ex}{%
    {\fontsize{9}{9}\selectfont\ensuremath{\pm #2}}%
  }%
}

\newcommand{\foncgain}[1]{\textcolor{DeltaBlue}{(#1)}}
\newcommand{\fonccmark}{\ding{51}}
\newcommand{\foncxmark}{\ding{55}}

\title{Rethinking Forward Noising: Calibrating Perturbation Directions for Training-Free Diffusion-Based Dataset Distillation}
\author{
    Yan Zhang,
    Muquan Li,
    Jingxian Zhang,
    Yizhuo Ma,
    Dongyang Zhang\thanks{Corresponding Author.}, 
    Shiwei Zhang
}
\affiliations{
     Institute of Intelligent Computing, University of Electronic Science and Technology of China, China\\
     
    \{zyan, muquanli2023, jingxian\_zhang, myz\}@std.uestc.edu.cn,  \{dyzhang,shiwei.zhang\}@uestc.edu.cn
}

\begin{document}

\maketitle

\begin{abstract}
Training-free diffusion-based dataset distillation reuses pretrained diffusion priors, which enables the efficient synthesis of compact datasets and avoids costly dataset-specific generator adaptation. However, existing methods mainly refine initialization or reverse-denoising guidance while overlooking the forward noising process. In this paper, we propose FoNC, a lightweight Forward Noising Calibration framework that explicitly calibrates perturbation directions during forward noising. We first introduce latent-centroid anchoring (LCA), which selects cluster-centered real latents as reliable and representative clean anchors. Targeted perturbation alignment (TPA) then injects a conservative class-consistent direction into Gaussian noise while preserving its original scale. Finally, we use preview-guided block filtering (PBF) to retain reliable  calibrated candidates and revert unsafe ones to isotropic noising under anchor-reliability and class-block-diversity constraints. Across ImageNette, ImageWoof, and ImageNet-100, integrating FoNC into three representative reverse-denoising baselines yields average Top-1 accuracy gains of 2.4, 1.8, and 1.7 percentage points, respectively, achieving state-of-the-art performance among training-free diffusion methods. To our knowledge, FoNC is the first diffusion-based dataset distillation method to explicitly calibrate the forward noising process.
\end{abstract}

\section{Introduction}
\label{sec:introduction}

Modern deep learning is increasingly data-hungry, while the cost of storing and repeatedly training on large-scale datasets has become a practical bottleneck for efficient model development~\cite{DBLP:conf/mm/LiZ0XLQ24,shen2026one,chunhui2026alignment,zhao2026specquant}. Dataset distillation (DD)~\cite{DBLP:journals/corr/DD,DBLP:journals/corr/abs-2605-20606} addresses this issue by condensing a large training set into a compact synthetic set such that models trained on the distilled data can approach the performance of models trained on the full data~\cite{DBLP:journals/corr/DD}. Recent DD methods have explored gradient matching~\cite{DBLP:conf/iclr/GM_GM}, trajectory matching~\cite{DBLP:conf/cvpr/MTT,li2026efficient}, distribution matching~\cite{DBLP:conf/wacv/DSM_DSM}, decoupled optimization~\cite{DBLP:conf/nips/DeD_SRR,li2026fixed}, and parameterization~\cite{DBLP:conf/icml/GM_ESDP}, making DD attractive for low-resource
training~\cite{DBLP:conf/cvpr/Dif_MD,DBLP:conf/aaai/LiZDXQ25},
scalable evaluation~\cite{DBLP:conf/icml/networksearching1,DBLP:journals/tmm/LiMZBQL26},
architecture search~\cite{DBLP:conf/icml/networksearching1,shen2026unified},
and data-efficient deployment~\cite{DBLP:journals/pami/Survey3,tian2026stpe,zhao2026twla}.

\begin{figure}[!t]
    \centering
    \includegraphics[width=1.00\columnwidth]{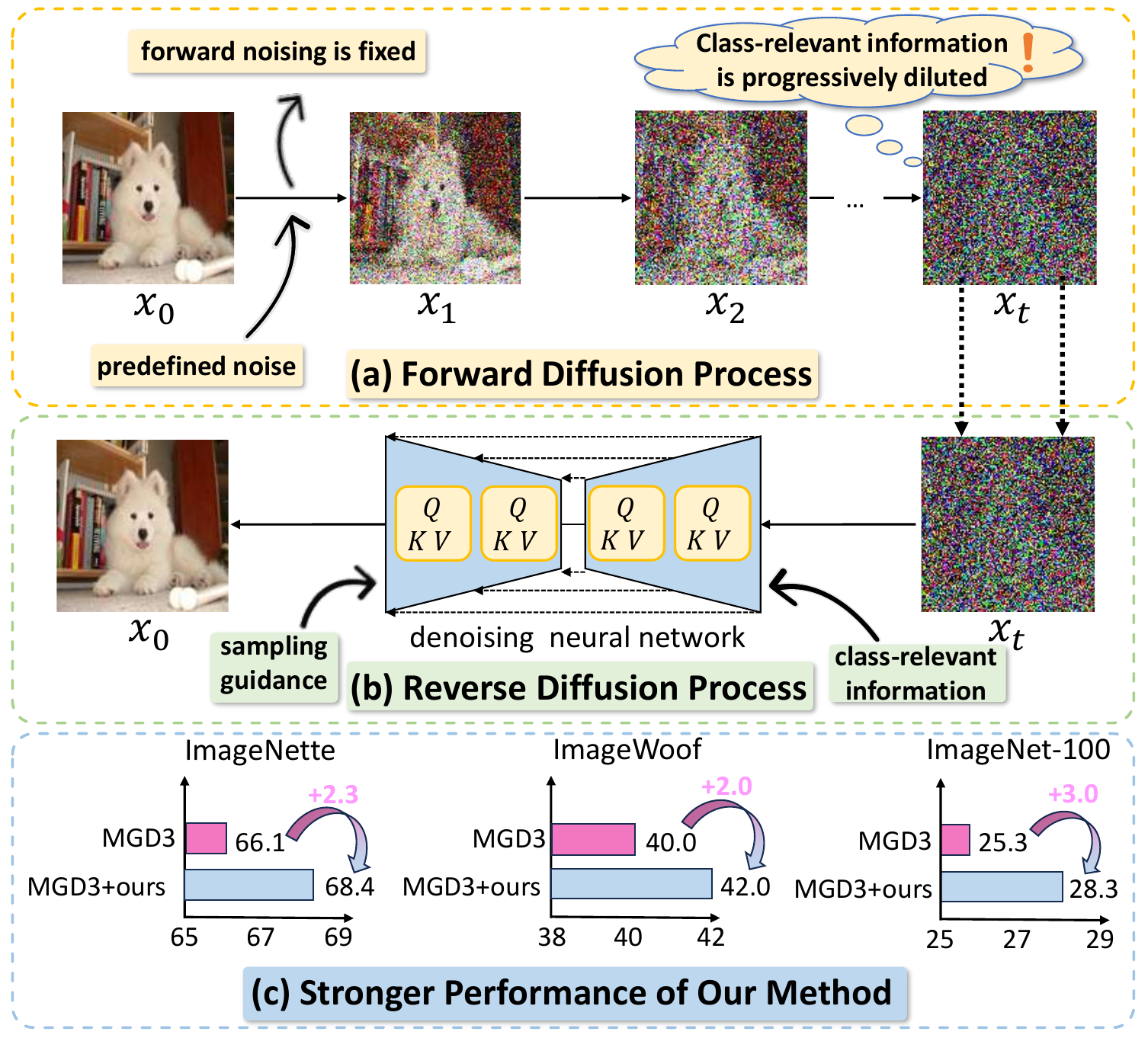}
    \caption{Motivation of FoNC. Existing training-free diffusion-based DD improves reverse denoising while leaving forward noising predefined, which dilutes class-relevant information (a--b).
    FoNC calibrates this overlooked stage and consistently improves MGD$^3$ across three datasets (c).}
    \label{fig:principle}
\end{figure}

However, as DD moves toward high-resolution and large-scale settings, directly optimizing synthetic images or repeatedly matching training dynamics becomes increasingly expensive~\cite{DBLP:conf/cvpr/MTT,DBLP:conf/iclr/DATM,DBLP:conf/cvpr/Dif_MD}. Generative models are therefore introduced into dataset distillation for their ability to store dataset knowledge in generator parameters, thereby enabling the synthesis of compact datasets of flexible sizes~\cite{DBLP:journals/corr/GAN_ITGAN,DBLP:conf/cvpr/GAN_DGP,DBLP:conf/cvpr/Dif_MD,ma2026efficient}. Among them, diffusion models have become the mainstream backbone due to their strong performance in image synthesis~\cite{DBLP:conf/nips/HoJA20,DBLP:conf/cvpr/RombachBLEO22,DBLP:conf/iccv/PeeblesX23}. Early diffusion-based DD methods usually adapt the generative process through model fine-tuning or synthetic representation optimization~\cite{DBLP:conf/cvpr/Dif_MD,DBLP:conf/cvpr/Dif_D4M,DBLP:conf/eccv/SuHLTSOH24}. To avoid the expensive cost of dataset-specific generator adaptation, recent studies increasingly turn to training-free or lightweight diffusion paradigms, including mode-guided generation in MGD$^3$~\cite{DBLP:conf/icml/Chan-SantiagoTN25}, core-distribution discovery and alignment in CoDA~\cite{DBLP:journals/corr/abs-2512-03844}, and hierarchical manifold guidance in ManifoldGD~\cite{roy2026manifoldgd}. These studies demonstrate the potential of pretrained diffusion priors for scalable DD, offering flexible compact-dataset synthesis while reducing costly dataset-specific adaptation.

Despite this progress, existing training-free diffusion-based DD methods still leave one key stage underexplored: forward noising. As shown in Fig.~\ref{fig:principle}, existing training-free diffusion-based DD methods primarily inject class-relevant information during reverse denoising, while largely overlooking the forward noising stage that constructs the reverse-entry state~\cite{DBLP:conf/icml/Chan-SantiagoTN25,DBLP:journals/corr/abs-2512-03844,roy2026manifoldgd,DBLP:journals/corr/abs-2605-03877,ganset}. In standard diffusion formulations, the noise schedule and perturbation distribution are usually predefined, so the forward noising stage is commonly used as a default stochastic transformation rather than being explicitly designed~\cite{DBLP:conf/nips/HoJA20,DBLP:conf/cvpr/RombachBLEO22}. This default treatment overlooks the coupling among initialization, forward noising, and reverse denoising: the clean anchor selected at initialization is converted by forward noising into the reverse-entry state, from which the frozen denoiser recovers a clean sample. Consequently, even with the same anchor and denoiser, changing only the perturbation direction of forward noising can alter how the anchor enters the reverse process, thereby affecting the semantic consistency and diversity of generated distilled samples. This motivates us to revisit the role of forward noising and ask: \emph{how can we design a forward noising strategy that effectively improves the reverse-entry state under a frozen diffusion prior?}

To address this question, we propose FoNC, a lightweight Forward Noising Calibration framework for diffusion-based dataset distillation. To obtain reliable starting points, we introduce latent-centroid anchoring (LCA), which selects cluster-centered real latent anchors from class-specific latent pools. We then calibrate the perturbation itself through targeted perturbation alignment (TPA), which injects a conservative class-consistent direction while preserving the standard forward noise scale. Finally, to prevent unreliable calibrated candidates from causing class drift or reducing class-block diversity, we design preview-guided block filtering (PBF), which uses lightweight one-step teacher previews to retain reliable calibrated candidates and revert unsafe ones to isotropic noising under a diversity constraint. Across our evaluations, FoNC improves downstream classification accuracy and generalization while keeping the diffusion prior frozen and overhead lightweight. To our knowledge, FoNC is the first training-free diffusion-based DD method that explicitly calibrates the forward noising stage.

In summary, our contributions are fourfold:
\begin{itemize}
    \item \textbf{Forward noising for reverse-entry calibration.} 
    We are the first to explore the impact of forward noising directions on training-free diffusion-based DD and propose FoNC, a Forward Noising Calibration framework.

    \item \textbf{Latent-centroid anchoring for initialization.} 
    We propose latent-centroid anchoring (LCA) to select cluster-centered real latent anchors as reliable and representative starting points for calibrated forward noising.

    \item \textbf{Calibrated noising with preview filtering.}
    We design targeted perturbation alignment (TPA) to inject a conservative class-consistent direction while preserving the standard forward-noise scale, and preview-guided block filtering (PBF) to retain reliable candidates and revert unsafe ones to isotropic noising under a diversity constraint.

    \item \textbf{Consistent and efficient empirical gains.}
    On ImageNette, ImageWoof, and ImageNet-100, FoNC consistently improves multiple training-free diffusion baselines by 1.7--2.4 percentage points on average, enabling the resulting variants to achieve state-of-the-art performance.
\end{itemize}

\section{Related Work}
\label{sec:related_work}

\subsection{Dataset Distillation}
Dataset distillation aims to synthesize a compact training set that
can replace a much larger real dataset for model training
~\cite{DBLP:journals/corr/DD,li2026beyond}. Early formulations optimize synthetic
images through costly bilevel objectives. Subsequent works reduce or reformulate
this cost by matching gradients
~\cite{DBLP:conf/iclr/GM_GM,DBLP:conf/icml/GM_DSA},
training trajectories
~\cite{DBLP:conf/cvpr/MTT,DBLP:conf/cvpr/FTD,DBLP:conf/iclr/DATM},
or feature distributions
~\cite{DBLP:conf/wacv/DSM_DSM}
between real and synthetic data.

\subsection{Diffusion-Based Dataset Distillation}
To improve the scalability and expressiveness of distilled data, recent methods introduce diffusion priors into dataset distillation~\cite{DBLP:conf/eccv/SuHLTSOH24,DBLP:conf/icml/ZhaoWJGW00L25,DBLP:conf/iccv/WangZWSLY25}. Minimax~\cite{DBLP:conf/cvpr/Dif_MD} diffusion first formulates diffusion-based distilled-data generation as a minimax optimization problem to improve the informativeness of generated samples. Building on latent diffusion priors, D4M~\cite{DBLP:conf/cvpr/Dif_D4M} further disentangles category-level and instance-level information to synthesize more class-representative distilled data. These methods benefit from the strong synthesis ability of adapted diffusion models, but their dataset-specific adaptation still brings considerable computation and memory costs. To reduce the cost of adapting diffusion models, recent studies further explore training-free or lightweight paradigms that reuse pretrained diffusion priors~\cite{DBLP:journals/corr/abs-2512-03844,roy2026manifoldgd}. Along this direction, MGD$^3$~\cite{DBLP:conf/icml/Chan-SantiagoTN25} guides generation with mode information to improve sample diversity and class coverage; DMGD~\cite{DBLP:journals/corr/abs-2605-03877} combines semantic matching with distribution matching to preserve class semantics and align the target distribution structure; and SCG~\cite{ganset} introduces set-coupled guidance to coordinate synthetic samples and optimize set-level statistics during diffusion sampling. These methods improve the flexibility of diffusion-based DD by reducing reliance on generator fine-tuning. Nevertheless, existing training-free designs mainly focus on better initialization or stronger denoising guidance, while the forward noising process remains largely treated as a default component rather than an explicit design space.

\section{Preliminaries}

\subsection{Diffusion-Based Dataset Distillation}

Diffusion-based dataset distillation constructs distilled samples through generative sampling with pretrained diffusion priors~\cite{DBLP:conf/cvpr/Dif_MD,DBLP:conf/cvpr/Dif_D4M,zhao2025quark,zhao2026all}, with the generative process consisting of forward noising and reverse denoising~\cite{DBLP:conf/nips/HoJA20,DBLP:conf/cvpr/RombachBLEO22}. The forward process gradually adds Gaussian noise $\epsilon$ to a clean data state $z_0$ and obtains the noisy state $z_t$ at timestep $t$:
\begin{equation}
z_t
=
\sqrt{\bar{\alpha}_t}z_0
+
\sqrt{1-\bar{\alpha}_t}\epsilon,
\quad
\epsilon\sim\mathcal{N}(0,\mathbf{I}),
\label{eq:forward_process}
\end{equation}
where $\bar{\alpha}_t$ is determined by the predefined noise schedule. The reverse denoising process uses a denoising network $\epsilon_\theta(z_t,t,c)$ to predict the injected noise. The denoising network is trained by minimizing the standard noise-prediction objective~\cite{DBLP:conf/nips/HoJA20}:
\begin{equation}
\mathcal{L}_{\mathrm{DM}}
=
\mathbb{E}_{z_0,\epsilon,t}
\left[
\left\|
\epsilon_\theta(z_t,t,c)-\epsilon
\right\|_2^2
\right],
\label{eq:diffusion_objective}
\end{equation}
where $c$ denotes the optional class or semantic condition.
After training, sampling starts from a noisy state and iteratively applies the denoiser to recover a clean sample. In training-free diffusion-based DD, the denoiser is frozen and used as a generative prior to synthesize the compact distilled set~\cite{DBLP:conf/icml/Chan-SantiagoTN25,DBLP:journals/corr/abs-2512-03844,zhao2026bwla,roy2026manifoldgd}. Although the diffusion prior provides strong generation capability, existing methods mainly focus on improving generation guidance or sample initialization, while how the forward noising process affects the reverse-denoising process remains largely underexplored~\cite{DBLP:journals/corr/abs-2605-03877,zhao2026loopquant,ganset}.

\section{Method}

\begin{figure*}[!t]
    \centering
    \includegraphics[width=\textwidth]{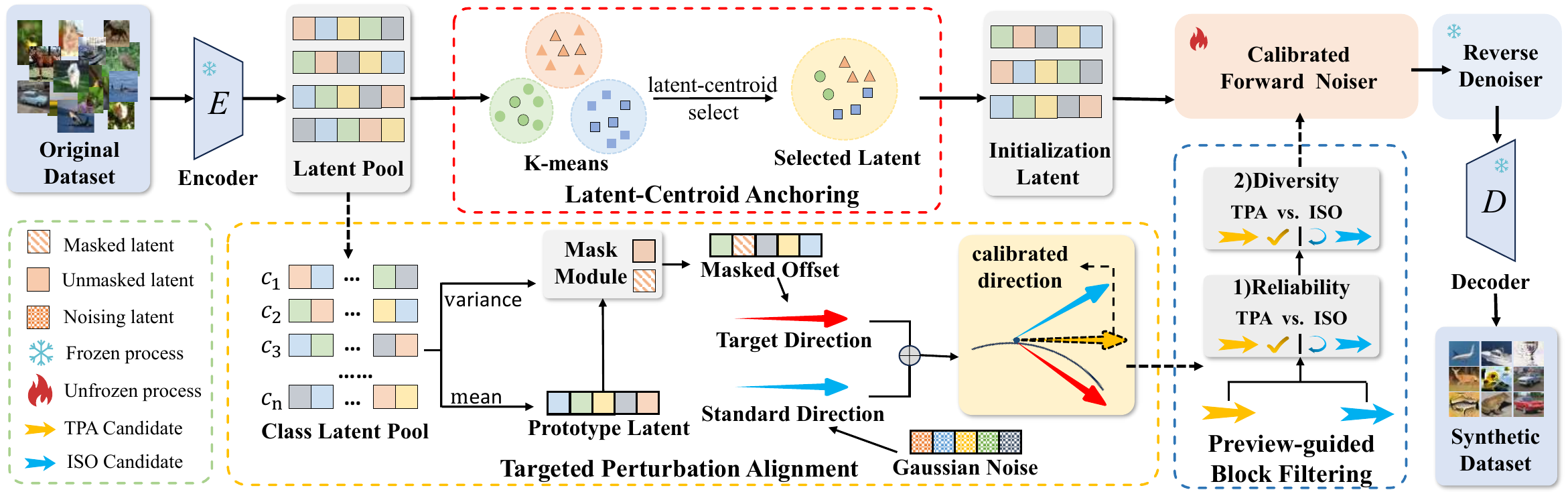}
    \caption{Overview of FoNC. LCA selects cluster-centered real latent
anchors for representative initialization. TPA injects a variance-aware
class direction into Gaussian noise while preserving its original scale.
PBF uses one-step teacher previews to retain reliable candidates,
revert unsafe ones to isotropic noising, and maintain class-block
diversity.}
    \label{fig:method}
\end{figure*}

In this section, we present FoNC, a lightweight Forward Noising Calibration framework for training-free diffusion-based dataset distillation. Fig.~\ref{fig:method} provides an overview of the proposed framework. We first analyze how forward noising determines the reverse-entry state and provide a controlled experiment. We then introduce three components: latent-centroid anchoring (LCA) selects representative real latent anchors, targeted perturbation alignment (TPA) constructs conservative class-consistent perturbations while preserving the forward-noise scale, and preview-guided block filtering (PBF) uses one-step teacher previews to retain reliable candidates and prevent class-block diversity degradation.

\begin{figure}[t]
 \centering
 \IfFileExists{Figure/motivation.pdf}
 {\includegraphics[width=\linewidth]{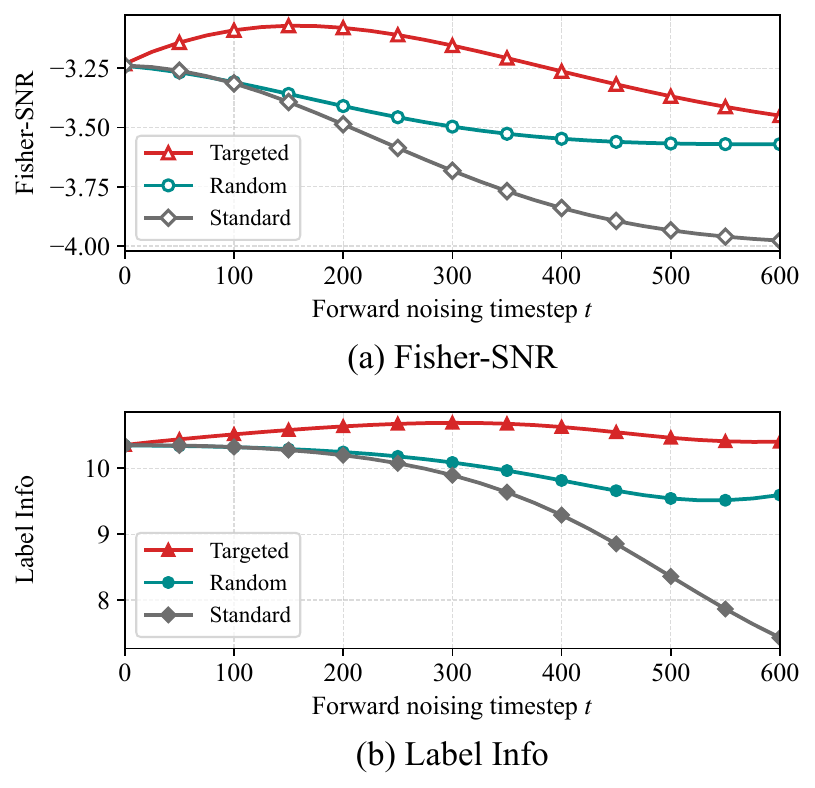}}
 {\fbox{\parbox{0.92\linewidth}{\centering Figure placeholder:
 motivation.pdf}}}
 \caption{Comparison of Fisher-SNR and Label Info for \textbf{Standard}, \textbf{Random}, and \textbf{Targeted} calibrated directions.}
 \label{fig:motivation}
\end{figure}

\subsection{Why Forward Noising Matters}

Existing diffusion-based dataset distillation methods usually treat the forward noising process as a predefined stochastic transformation~\cite{DBLP:conf/icml/Chan-SantiagoTN25,DBLP:journals/corr/abs-2605-03877,ganset}. However, reverse denoising does not start directly from the clean anchor $z_0$, but from the noisy latent state $z_t$. Under the standard noise-prediction parameterization~\cite{DBLP:conf/nips/HoJA20,DBLP:conf/cvpr/RombachBLEO22}, the one-step clean-state estimate $\hat{z}_0(z_t,t,c)$ from the noisy state $z_t$ at timestep $t$ can be written as
\begin{equation}
\hat{z}_0(z_t,t,c)
=
\frac{
z_t
-
\sqrt{1-\bar{\alpha}_t}
\epsilon_\theta(z_t,t,c)
}{
\sqrt{\bar{\alpha}_t}
},
\label{eq:clean_state_estimate}
\end{equation}
where $\epsilon_\theta(\cdot)$ is the frozen diffusion denoising network, $\bar{\alpha}_t$ is the cumulative noise schedule coefficient at timestep $t$, and $c$ denotes the semantic condition. Eqn.~\ref{eq:clean_state_estimate} indicates that reverse sampling is driven by the noisy state $z_t$, rather than being determined by the clean anchor $z_0$ alone.

To explicitly characterize this dependency, we introduce the forward
noising policy $\pi$ and denote its induced perturbation by
$\epsilon^\pi$. Replacing the standard Gaussian perturbation
$\epsilon$ in Eqn.~\ref{eq:forward_process} with $\epsilon^\pi$
produces the policy-dependent reverse-entry state $z_t^\pi$.
The standard isotropically noised state $z_t^{\mathrm{iso}}$ is
recovered when $\epsilon^\pi=\epsilon$. For a fixed anchor
$z_0$ and timestep $t$, changing the perturbation alters the
reverse-entry state by
\begin{equation}
z_t^\pi-z_t^{\mathrm{iso}}
=
\sqrt{1-\bar{\alpha}_t}
\left(\epsilon^\pi-\epsilon\right),
\label{eq:policy_difference}
\end{equation}
Eqn.~\ref{eq:policy_difference} shows that changing the perturbation during forward noising alters the reverse-entry state, thereby changing how the same anchor enters the reverse process.
To empirically validate this observation, we conduct a controlled
forward-noising experiment. Specifically, we vary
only the noising direction and evaluate the resulting reverse-entry
states using two complementary metrics: Fisher-SNR, which measures
class separability relative to within-class dispersion, and Label
Info, which measures the label-dependent statistical structure
retained after noising, with metric definitions provided in Appendix~B.
Under this setting, we consider three noising directions:
\begin{itemize}
    \setlength{\itemsep}{1pt}
    \setlength{\topsep}{2pt}
    \setlength{\parsep}{0pt}

    \item \textbf{Standard}: This baseline follows the standard isotropic Gaussian noising process.

    \item \textbf{Random}: Starting from Standard, this variant augments the base Gaussian perturbation with the class direction of a randomly selected non-target class.

    \item \textbf{Targeted}: Starting from Standard, this variant augments the base Gaussian perturbation with a target-class direction constructed by the targeted perturbation alignment (TPA) module introduced later in this section.
\end{itemize}

As shown in Fig.~\ref{fig:motivation}, both \textbf{Random} and \textbf{Targeted} achieve higher Fisher-SNR and Label Info than \textbf{Standard}. This demonstrates that modifying the perturbation direction during forward noising can preserve more class-relevant information in the reverse-entry state, validating the importance of forward noising as a calibration stage. Moreover, \textbf{Targeted} consistently outperforms \textbf{Random} on both metrics, confirming that the target-consistent direction constructed by TPA is more effective than an arbitrarily selected class direction.

\subsection{Latent-Centroid Anchoring}
\label{sec:lca}

We first propose latent-centroid anchoring (LCA) to select cluster-centered real latents as clean anchors, thereby providing reliable and representative starting points for subsequent forward noising calibration.

For each class $c$, we encode real training samples with the encoder $E$ into
the generative state space and obtain a class-specific anchor pool
$\mathcal{Z}_c=\{E(x_i)\mid y_i=c\}$. To preserve class-level
diversity, we apply $K$-means clustering~\cite{DBLP:journals/tit/Lloyd82} to $\mathcal{Z}_c$ and partition it into
$K$ clusters. For the $k$-th cluster, we select the encoded real sample closest
to its centroid as the clean anchor $z_{c,k}$:
\begin{equation}
z_{c,k}
=
\arg\min_{z_i\in\mathcal{C}_{c,k}}
\|z_i-\mu_{c,k}\|_2,
\label{eq:lca_select}
\end{equation}
where $\mathcal{C}_{c,k}$ and $\mu_{c,k}$ denote the $k$-th cluster and its
centroid, respectively.
This anchor selection preserves class representativeness by choosing cluster-centered real latents and maintains diversity by covering multiple class-level regions. This provides a reliable starting point for subsequent noising calibration and reverse generation.

\subsection{Targeted Perturbation Alignment}

Building on the reliable anchors selected by LCA, we propose targeted perturbation alignment (TPA) to calibrate how these anchors enter the reverse process. TPA estimates stable class-consistent directions, suppresses unstable latent dimensions, and integrates the resulting direction into Gaussian noise while preserving the standard forward-noise scale. 

To obtain a class-consistent direction, we first summarize each class in latent space. For class $c$, given the class latent pool $\mathcal{Z}_c$, we compute the prototype $p_c$ and element-wise variance $v_c$:
\begin{equation}
p_c
=
\frac{1}{|\mathcal{Z}_c|}
\sum_{z_i\in\mathcal{Z}_c} z_i,
\quad
v_c
=
\frac{1}{|\mathcal{Z}_c|}
\sum_{z_i\in\mathcal{Z}_c}
(z_i-p_c)\odot(z_i-p_c),
\label{eq:tpa_stats}
\end{equation}
where $p_c$ estimates the coarse class location, $v_c$ measures the intra-class fluctuation of each latent dimension, and $\odot$ denotes element-wise multiplication.

After estimating the class prototype and element-wise variance, we down-weight unstable latent dimensions to construct a class-consistent direction. We convert $v_c$ into a soft stability mask $m_c=\sigma((\tau_v-v_c)/\gamma)$, where $\sigma(\cdot)$ denotes the sigmoid function, $\tau_v$ sets the variance threshold, and $\gamma$ controls the softness of the transition. Under this mask, dimensions with lower intra-class variance receive larger weights. We then apply the mask to the offset between each class prototype and the global mean prototype:
\begin{equation}
\bar{p}
=
\frac{1}{C}\sum_{j=1}^{C}p_j,
\quad
d_c =
\frac{
m_c\odot(p_c-\bar{p})
}{
\|m_c\odot(p_c-\bar{p})\|_2+\delta
},
\label{eq:tpa_direction}
\end{equation}
where $\bar{p}$ denotes the mean prototype over the $C$ classes and $\delta$ is a small numerical stabilizer. The resulting $d_c$ is a numerically stabilized, approximately $\ell_2$-normalized conservative proxy for stable class-discriminative structure, rather than a guaranteed semantic ground-truth vector.

For an anchor $z_{c,k}$ and a Gaussian perturbation $\epsilon_{c,k,t}\sim\mathcal{N}(0,\mathbf{I})$, the mixed direction is
\begin{equation}
\bar{u}_{c,k,t}
=
\sqrt{1-\rho^2}
\frac{\epsilon_{c,k,t}}{\|\epsilon_{c,k,t}\|_2+\delta}
+
\rho d_c,
\quad
\rho\in[0,1),
\label{eq:tpa_mix}
\end{equation}
where $\rho$ controls the strength of the class-consistent bias.
To keep the calibrated perturbation close to the scale of the standard forward process, we renormalize the mixed direction and rescale it using the original noise norm:
\begin{equation}
\tilde{\epsilon}_{c,k,t}
=
\|\epsilon_{c,k,t}\|_2
\frac{
\bar{u}_{c,k,t}
}{
\|\bar{u}_{c,k,t}\|_2+\delta
},
\label{eq:tpa_rescale}
\end{equation}
where $\tilde{\epsilon}_{c,k,t}$ denotes the final calibrated perturbation used for forward noising.
Replacing the standard Gaussian perturbation with $\tilde{\epsilon}_{c,k,t}$ gives the TPA noised state:
\begin{equation}
z_{c,k,t}^{\mathrm{tpa}}
=
\sqrt{\bar{\alpha}_t} z_{c,k}
+
\sqrt{1-\bar{\alpha}_t}\tilde{\epsilon}_{c,k,t},
\label{eq:tpa_state}
\end{equation}
where $z_{c,k,t}^{\mathrm{tpa}}$ serves as a calibrated candidate reverse-entry state. When $\rho=0$, the calibrated perturbation $\tilde{\epsilon}_{c,k,t}$ approximately recovers the original Gaussian perturbation.  

Overall, TPA calibrates forward noising by combining a stable target-class direction with the original Gaussian perturbation, balancing class-information preservation and diffusion-prior compatibility. The class-consistent direction compensates for label-relevant information lost during forward noising, while the Gaussian component keeps the reverse-entry state close to the distribution expected by the frozen denoiser during reverse sampling.

\subsection{Preview-guided Block Filtering}
\label{sec:pbf}

We revisit Fig.~\ref{fig:motivation} and observe that, although \textbf{Targeted} consistently preserves more class-relevant structure than \textbf{Standard}, its Fisher-SNR and Label Info scores decline beyond a certain timestep, suggesting that calibrated noising may not be uniformly reliable across reverse-entry states. Moreover, TPA applies the same class-consistent direction $d_c$ to all anchors of class $c$, which may over-align calibrated candidates within a low-IPC class block. These two observations expose two potential risks before reverse generation: \textbf{Risk 1: anchor-level reliability degradation}, where calibration may reduce the target-class reliability of individual anchors; and \textbf{Risk 2: class-block diversity degradation}, where overly similar calibrated candidates may reduce within-class diversity. To prevent these risks, we introduce preview-guided block filtering (PBF), which conservatively selects between TPA and isotropic noising before the final reverse process.

To evaluate candidate quality without expensive full sampling, we use
a lightweight one-step preview. For each anchor $z_{c,k}$ and each
noising strategy $s\in\{\mathrm{iso},\mathrm{tpa}\}$, let
$z^s_{c,k,t}$ denote the corresponding noised state at timestep $t$.
Following Eqn.~\ref{eq:clean_state_estimate}, we estimate its clean
state as
\begin{equation}
\hat{z}^s_{c,k}
=
\frac{
z^s_{c,k,t}
-
\sqrt{1-\bar{\alpha}_t}
\epsilon_\theta(z^s_{c,k,t},t,c)
}{
\sqrt{\bar{\alpha}_t}
},
\label{eq:pbf_preview}
\end{equation}
where $\epsilon_\theta(\cdot)$ is the frozen denoising network. We then
decode the estimated clean state using the decoder $D(\cdot)$ to obtain
the preview image
$\hat{x}^s_{c,k}=D(\hat{z}^s_{c,k})$.
To support both reliability and diversity evaluation, the teacher measures the target-class probability and feature representation of each preview:
\begin{equation}
r^s_{c,k}
=
q_T(c\mid \hat{x}^s_{c,k}),
\quad
h^s_{c,k}
=
H_T(\hat{x}^s_{c,k}),
\label{eq:pbf_score_feature}
\end{equation}
where $q_T(c\mid x)$ denotes the probability assigned to class $c$ by the teacher, and $H_T(x)$ denotes the corresponding teacher feature representation.

Specifically, we first apply an anchor-level reliability rule for \textbf{Risk 1}. For each anchor, we retain the TPA candidate if its target-class reliability falls no more than $\eta_R$ below that of the isotropic preview, i.e., $r^{\mathrm{tpa}}_{c,k} \geq r^{\mathrm{iso}}_{c,k}-\eta_R$; otherwise, we revert it to isotropic noising.

\definecolor{DeltaBlue}{RGB}{0,0,255}

\begin{table*}[t]
\centering
\begingroup

\definecolor{MainShade}{RGB}{243,243,243}

\fontsize{9}{10.2}\selectfont
\setlength{\tabcolsep}{2.2pt}
\renewcommand{\arraystretch}{1.10}
\setlength{\arrayrulewidth}{0.35pt}
\arrayrulecolor{black}


\providecommand{\foncstd}[1]{}
\renewcommand{\foncstd}[1]{%
  \kern0.02em%
  \raisebox{-0.10ex}{%
    {\fontsize{6}{6.3}\selectfont
     \normalfont\ensuremath{\pm #1}}%
  }%
}

\providecommand{\foncstdu}[1]{}
\renewcommand{\foncstdu}[1]{%
  \kern0.02em%
  \raisebox{0.10ex}{%
    {\fontsize{6}{6.3}\selectfont
     \normalfont\ensuremath{\pm #1}}%
  }%
}

\providecommand{\foncacc}[2]{}
\renewcommand{\foncacc}[2]{%
  #1\foncstd{#2}%
}

\providecommand{\foncbacc}[2]{}
\renewcommand{\foncbacc}[2]{%
  \textbf{#1}\foncstd{#2}%
}

\providecommand{\foncuacc}[2]{}
\renewcommand{\foncuacc}[2]{%
  \underline{#1}\foncstdu{#2}%
}

\providecommand{\foncubacc}[2]{}
\renewcommand{\foncubacc}[2]{%
  \underline{\textbf{#1}}\foncstdu{#2}%
}


\begin{tabular}{@{}
>{\centering\arraybackslash}m{0.080\textwidth}|
>{\hspace{2.2pt}\raggedright\arraybackslash}m{0.116\textwidth}
>{\raggedright\arraybackslash}m{0.052\textwidth}|
*{3}{>{\centering\arraybackslash}m{0.082\textwidth}}|
*{3}{>{\centering\arraybackslash}m{0.082\textwidth}}|
*{2}{>{\centering\arraybackslash}m{0.082\textwidth}}
@{}}


\specialrule{0.08em}{0pt}{0.65ex}

& \multirow{2}{*}{Method}
& \multirow{2}{*}{Prior}
& \multicolumn{3}{c|}{\textbf{ImageNette}}
& \multicolumn{3}{c|}{\textbf{ImageWoof}}
& \multicolumn{2}{c}{\textbf{ImageNet-100}} \\

\cmidrule(l{0.55em}r{0.55em}){4-6}
\cmidrule(l{0.55em}r{0.55em}){7-9}
\cmidrule(l{0.55em}r{0.55em}){10-11}

& & & 10 & 20 & 50 & 10 & 20 & 50 & 10 & 20 \\

\specialrule{0.05em}{0.65ex}{0.65ex}


\multirow{4}{*}{\shortstack[c]{Reference\\Baselines}}
& Random & --
& \foncacc{54.2}{1.6}
& \foncacc{63.5}{0.5}
& \foncacc{76.1}{1.1}
& \foncacc{29.4}{0.8}
& \foncacc{32.7}{0.4}
& \foncacc{47.2}{1.3}
& \foncacc{19.1}{0.4}
& \foncacc{26.7}{0.5} \\

& DM & --
& \foncacc{60.8}{0.6}
& \foncacc{66.5}{1.1}
& \foncacc{76.2}{0.4}
& \foncacc{30.3}{1.2}
& \foncacc{35.2}{0.6}
& \foncacc{47.1}{1.1}
& --
& -- \\

& IDC-1 & --
& --
& --
& --
& \foncacc{39.1}{0.5}
& \foncacc{43.4}{0.3}
& \foncacc{48.3}{1.0}
& \foncacc{25.7}{0.1}
& \foncacc{29.9}{0.2} \\

& DiT & DiT
& \foncacc{59.1}{0.7}
& \foncacc{64.8}{1.2}
& \foncacc{73.3}{0.9}
& \foncacc{34.7}{0.5}
& \foncacc{41.1}{0.8}
& \foncacc{49.3}{0.2}
& \foncacc{26.1}{0.6}
& \foncacc{33.2}{0.5} \\

\specialrule{0.04em}{0.60ex}{0.60ex}


\multirow{5}{*}{\shortstack[c]{Adapted\\Diffusion}}
& Minimax & DiT
& \foncacc{62.0}{0.2}
& \foncacc{66.8}{0.4}
& \foncacc{76.6}{0.2}
& \foncacc{39.2}{1.3}
& \foncacc{45.8}{0.5}
& \foncacc{56.3}{1.0}
& \foncacc{24.8}{0.2}
& \foncacc{32.3}{0.1} \\

& D$^4$M & LDM
& \foncacc{60.9}{1.7}
& \foncacc{66.3}{1.3}
& \foncacc{77.7}{1.1}
& \foncacc{33.2}{2.1}
& \foncacc{40.1}{1.6}
& \foncacc{51.7}{3.2}
& --
& -- \\

& VLCP & SDv1.5
& \foncacc{64.8}{3.6}
& \foncacc{71.4}{0.5}
& \foncacc{81.2}{0.8}
& \foncacc{39.5}{1.5}
& \foncacc{44.5}{2.2}
& \foncacc{57.3}{0.5}
& --
& -- \\

& IMS$^3$ & DiT
& \foncacc{62.9}{1.2}
& \foncacc{71.6}{0.7}
& \foncuacc{84.2}{1.0}
& \foncuacc{41.8}{0.3}
& \foncacc{45.8}{1.2}
& \foncacc{60.1}{0.7}
& \foncuacc{28.4}{0.2}
& \foncacc{34.8}{0.2} \\

\specialrule{0.04em}{0.60ex}{0.60ex}


\multirow{13}{*}{\shortstack[c]{Frozen\\Diffusion}}
& IGD & DiT
& \foncacc{65.8}{1.5}
& \foncacc{70.5}{1.8}
& \foncacc{79.8}{1.6}
& \foncacc{40.5}{1.1}
& \foncacc{43.8}{1.6}
& \foncuacc{61.8}{1.6}
& \foncacc{25.0}{0.8}
& \foncacc{32.8}{1.4} \\

& MGD$^3$ & DiT
& \foncacc{66.1}{2.6}
& \foncacc{70.8}{0.6}
& \foncacc{79.0}{1.5}
& \foncacc{40.0}{2.1}
& \foncacc{43.2}{1.8}
& \foncacc{55.8}{2.1}
& \foncacc{25.3}{0.7}
& \foncacc{33.3}{1.3} \\

& CoDA & SDXL
& \foncacc{66.8}{0.4}
& \foncacc{70.8}{0.5}
& \foncacc{80.5}{0.7}
& \foncacc{38.4}{1.0}
& \foncacc{41.5}{0.9}
& \foncacc{57.5}{1.5}
& \foncacc{24.8}{1.0}
& \foncacc{32.5}{1.5} \\

& ManifoldGD & DiT
& \foncacc{65.9}{1.6}
& \foncacc{71.3}{0.6}
& \foncacc{79.8}{1.5}
& \foncacc{37.9}{0.6}
& \foncacc{45.0}{0.8}
& \foncacc{57.0}{1.0}
& \foncacc{27.0}{0.7}
& \foncacc{34.6}{0.8} \\

& EVLF$^*$ & DiT
& \foncacc{65.8}{1.8}
& \foncacc{72.0}{0.9}
& \foncacc{79.7}{0.4}
& \foncacc{38.9}{0.5}
& \foncacc{44.6}{1.1}
& \foncacc{58.3}{1.3}
& \foncacc{25.8}{1.1}
& \foncacc{32.8}{1.3} \\

& DMGD & DiT
& \foncacc{67.9}{0.3}
& \foncacc{72.1}{0.8}
& \foncacc{79.8}{0.7}
& \foncacc{40.4}{1.4}
& \foncacc{46.2}{1.8}
& \foncacc{59.5}{1.1}
& \foncacc{26.2}{0.9}
& \foncacc{34.0}{1.5} \\

& SCG$^*$ & DiT
& \foncacc{66.8}{0.8}
& \foncuacc{75.0}{2.1}
& \foncacc{82.3}{1.7}
& \foncacc{38.8}{1.3}
& \foncacc{45.0}{1.6}
& \foncacc{59.1}{1.5}
& \foncacc{26.7}{0.8}
& \foncacc{34.8}{1.0} \\


\noalign{\vskip 0.18ex}
\cmidrule[0.025em](l{0.55em}r{0.55em}){2-11}
\noalign{\vskip 0.02ex}

\rowcolor{MainShade}\cellcolor{white}
& \mbox{\textbf{MGD$^3$+FoNC}} & DiT
& \foncuacc{68.4}{1.4}
& \foncacc{72.9}{0.6}
& \foncacc{81.6}{0.5}
& \foncbacc{42.0}{1.1}
& \foncacc{45.3}{0.4}
& \foncacc{58.9}{0.6}
& \foncacc{28.3}{0.7}
& \foncacc{35.3}{0.6} \\

\rowcolor{MainShade}\cellcolor{white}
& \textcolor{DeltaBlue}{$\Delta$} & --
& \textcolor{DeltaBlue}{+2.3}
& \textcolor{DeltaBlue}{+2.1}
& \textcolor{DeltaBlue}{+2.6}
& \textcolor{DeltaBlue}{+2.0}
& \textcolor{DeltaBlue}{+2.1}
& \textcolor{DeltaBlue}{+3.1}
& \textcolor{DeltaBlue}{+3.0}
& \textcolor{DeltaBlue}{+2.0} \\


\noalign{\vskip 0.18ex}
\cmidrule[0.025em](l{0.55em}r{0.55em}){2-11}
\noalign{\vskip 0.02ex}

\rowcolor{MainShade}\cellcolor{white}
& \mbox{\textbf{DMGD+FoNC}} & DiT
& \foncbacc{69.3}{1.1}
& \foncacc{74.7}{1.2}
& \foncacc{81.5}{0.7}
& \foncacc{41.6}{1.3}
& \foncbacc{47.7}{0.8}
& \foncbacc{62.3}{0.5}
& \foncacc{28.1}{1.1}
& \foncuacc{35.6}{0.9} \\

\rowcolor{MainShade}\cellcolor{white}
& \textcolor{DeltaBlue}{$\Delta$} & --
& \textcolor{DeltaBlue}{+1.4}
& \textcolor{DeltaBlue}{+2.6}
& \textcolor{DeltaBlue}{+1.7}
& \textcolor{DeltaBlue}{+1.2}
& \textcolor{DeltaBlue}{+1.5}
& \textcolor{DeltaBlue}{+2.8}
& \textcolor{DeltaBlue}{+1.9}
& \textcolor{DeltaBlue}{+1.6} \\


\noalign{\vskip 0.18ex}
\cmidrule[0.025em](l{0.55em}r{0.55em}){2-11}
\noalign{\vskip 0.02ex}

\rowcolor{MainShade}\cellcolor{white}
& \mbox{\textbf{SCG$^*$+FoNC}} & DiT
& \foncacc{68.3}{1.1}
& \foncbacc{76.4}{0.9}
& \foncbacc{84.3}{0.6}
& \foncacc{40.2}{1.0}
& \foncuacc{46.7}{0.9}
& \foncacc{60.9}{0.6}
& \foncbacc{28.7}{0.8}
& \foncbacc{36.4}{0.4} \\

\rowcolor{MainShade}\cellcolor{white}
& \textcolor{DeltaBlue}{$\Delta$} & --
& \textcolor{DeltaBlue}{+1.5}
& \textcolor{DeltaBlue}{+1.4}
& \textcolor{DeltaBlue}{+2.0}
& \textcolor{DeltaBlue}{+1.4}
& \textcolor{DeltaBlue}{+1.7}
& \textcolor{DeltaBlue}{+1.8}
& \textcolor{DeltaBlue}{+2.0}
& \textcolor{DeltaBlue}{+1.6} \\

\specialrule{0.04em}{0.42ex}{0.42ex}


& Full Dataset & --
& \foncacc{94.6}{0.5}
& \foncacc{94.6}{0.5}
& \foncacc{94.6}{0.5}
& \foncacc{87.5}{0.5}
& \foncacc{87.5}{0.5}
& \foncacc{87.5}{0.5}
& \foncacc{80.3}{0.2}
& \foncacc{80.3}{0.2} \\

\specialrule{0.08em}{0.65ex}{0pt}

\end{tabular}

\caption{Comparison with state-of-the-art methods on ImageNet subsets.
Bold and underlined values denote the best and second-best results among the compared distillation methods, respectively.
$^*$ indicates MGD$^3$-based variants, and $\Delta$ denotes the paired gain of each
FoNC-enhanced variant over its corresponding baseline.}
\label{tab:main_results}

\endgroup
\end{table*}

We then perform a class-block diversity check to prevent \textbf{Risk 2}. Let $h_{c,k}$ denote the teacher feature of the currently selected preview for anchor $z_{c,k}$. The class-block diversity is defined as the average pairwise cosine distance:
\begin{equation}
D_c
=
\frac{2}{K(K-1)}
\sum_{1\leq i<j\leq K}
\left(
1-\operatorname{cos}(h_{c,i},h_{c,j})
\right),
\label{eq:pbf_diversity}
\end{equation}
where $K$ is the number of anchors in class $c$, and
$\cos(\cdot,\cdot)$ denotes cosine similarity. We compare
the diversity in Eqn.~\ref{eq:pbf_diversity} with the all-isotropic baseline
$D_c^{\mathrm{iso}}$, computed using $h_{c,k}^{\mathrm{iso}}$
for all anchors. If the diversity drop exceeds the tolerance
$\eta_D$, we progressively revert selected TPA candidates
to isotropic noising until the diversity requirement is
satisfied, prioritizing those with the smallest target-class
reliability gains over their isotropic counterparts.

After the reliability and diversity constraints are applied, each anchor obtains its final noising strategy from $\{\mathrm{iso},\mathrm{tpa}\}$, and the corresponding noised state is used as the reverse-entry state for final generation. 
Overall, PBF serves as a conservative policy selection mechanism: it retains reliable calibrated candidates, reverts unsafe ones to isotropic noising, and requires only one-step previews before the final reverse-denoising process.

\section{Experiments}

\definecolor{DeltaBlue}{RGB}{0,0,255}

\providecommand{\foncgain}[1]{}
\renewcommand{\foncgain}[1]{%
  \kern0.03em%
  \raisebox{-0.10ex}{%
    {\fontsize{6}{6.3}\selectfont
     \normalfont\textcolor{DeltaBlue}{(#1)}}%
  }%
}

\begin{table}[t]
\centering
\begingroup

\fontsize{9}{10.0}\selectfont
\setlength{\tabcolsep}{0pt}
\renewcommand{\arraystretch}{1.03}
\setlength{\arrayrulewidth}{0.35pt}
\arrayrulecolor{black}

\begin{tabular*}{\columnwidth}{@{\extracolsep{\fill}}
>{\raggedright\arraybackslash}m{0.215\columnwidth}
>{\centering\arraybackslash}m{0.070\columnwidth}
|
>{\centering\arraybackslash}m{0.135\columnwidth}
>{\centering\arraybackslash}m{0.135\columnwidth}
>{\centering\arraybackslash}m{0.135\columnwidth}
>{\centering\arraybackslash}m{0.220\columnwidth}
@{}}

\specialrule{0.08em}{0pt}{0.28ex}

Architecture
& IPC
& DiT
& Minimax
& MGD$^3$
& FoNC$^*$ \\

\specialrule{0.05em}{0.16ex}{0.16ex}


\multirow{3}{*}{ConvNet-6}
& 10
& 34.2
& 37.0
& 34.3
& \mbox{\textbf{37.1}\foncgain{+2.8}} \\

& 20
& 36.1
& 37.6
& 38.6
& \mbox{\textbf{41.1}\foncgain{+2.5}} \\

& 50
& 46.5
& 53.9
& 53.8
& \mbox{\textbf{55.5}\foncgain{+1.7}} \\

\specialrule{0.025em}{0.08ex}{0.12ex}


\multirow{3}{*}{ResNetAP-10}
& 10
& 34.7
& 39.2
& 40.0
& \mbox{\textbf{42.0}\foncgain{+2.0}} \\

& 20
& 41.1
& \textbf{45.8}
& 43.2
& \mbox{45.3\foncgain{+2.1}} \\

& 50
& 49.3
& 56.3
& 55.8
& \mbox{\textbf{58.9}\foncgain{+3.1}} \\

\specialrule{0.025em}{0.08ex}{0.12ex}


\multirow{3}{*}{ResNet-18}
& 10
& 34.7
& 37.6
& 38.1
& \mbox{\textbf{40.8}\foncgain{+2.7}} \\

& 20
& 40.5
& 42.5
& 41.5
& \mbox{\textbf{43.8}\foncgain{+2.3}} \\

& 50
& 50.1
& 57.1
& 57.6
& \mbox{\textbf{58.6}\foncgain{+1.0}} \\

\specialrule{0.08em}{0.16ex}{0pt}

\end{tabular*}

\caption{Cross-architecture generalization.
Bold values denote the best results, and blue values indicate the gains.}
\label{tab:cross_architecture}

\endgroup
\end{table}

\subsection{Experimental Setup}
\subsubsection{Datasets and Neural Networks}
We evaluate FoNC on three ImageNet-1K subsets~\cite{DBLP:journals/ijcv/Imagenet1k,DBLP:conf/cvpr/Dif_MD}: ImageNette and ImageWoof, each containing 10 classes, and ImageNet-100, containing 100 classes. Unless otherwise specified, experiments are conducted with IPC $\in \{10,20,50\}$ on ImageNette and ImageWoof, and IPC $\in \{10,20\}$ on ImageNet-100, where IPC denotes the number of distilled images per class. All images are processed at a resolution of $256\times256$. We use ResNetAP-10~\cite{DBLP:conf/cvpr/Dif_MD} as the default evaluation network with ConvNet-6~\cite{DBLP:conf/icml/Chan-SantiagoTN25} and ResNet-18~\cite{DBLP:conf/cvpr/ResNet18} for cross-architecture evaluation.

\subsubsection{Baselines}
We compare FoNC with diffusion-based dataset distillation methods, including Random, DM~\cite{DBLP:conf/wacv/DSM_DSM}, IDC-1~\cite{DBLP:conf/icml/GM_ESDP}, DiT~\cite{DBLP:conf/cvpr/Dif_MD}, Minimax~\cite{DBLP:conf/cvpr/Dif_MD}, D$^4$M~\cite{DBLP:conf/cvpr/Dif_D4M}, VLCP~\cite{DBLP:conf/iccv/ZouLSWYZ25}, IMS$^3$~\cite{DBLP:journals/corr/abs-2603-13960}, IGD~\cite{DBLP:conf/iclr/Dif_IGD}, MGD$^3$~\cite{DBLP:conf/icml/Chan-SantiagoTN25}, CoDA~\cite{DBLP:journals/corr/abs-2512-03844}, ManifoldGD~\cite{roy2026manifoldgd}, EVLF~\cite{DBLP:journals/corr/abs-2603-07476}, DMGD~\cite{DBLP:journals/corr/abs-2605-03877}, and SCG~\cite{ganset}.

\subsubsection{Implementation Details}
Unless otherwise specified, we follow the official MGD$^3$
generation and evaluation settings~\cite{DBLP:conf/icml/Chan-SantiagoTN25} and use the ImageNet-pretrained DiT-XL/2-256~\cite{DBLP:conf/iccv/PeeblesX23} as the frozen diffusion prior.
We set the perturbation alignment strength to $\rho=0.15$
and use the same FoNC hyperparameters across all datasets
and IPC settings. We follow the hard-label protocol~\cite{DBLP:conf/cvpr/Dif_MD}
and report Top-1 test accuracy. For the default evaluation, we use
average pooling. All training-free methods are re-evaluated under the same pipeline with three runs per setting. We report the mean
and standard deviation in the main comparison and the mean
accuracy in the remaining experiments. All experiments are conducted on a single NVIDIA GeForce RTX 4090 GPU,
with further implementation details provided in Appendix~B.

\subsection{Performance Comparison}
\subsubsection{Main Results}
We compare FoNC with state-of-the-art methods on ImageNette, ImageWoof, and ImageNet-100 across multiple IPC settings. As shown in Tab.~\ref{tab:main_results}, the FoNC-enhanced variants achieve the best overall performance across all eight settings, demonstrating strong effectiveness across different datasets and IPC budgets.

More importantly, incorporating FoNC consistently improves all three reverse-denoising variants. Specifically, FoNC yields average gains of $2.4$, $1.8$, and $1.7$ percentage points over MGD$^3$, DMGD, and SCG$^*$, respectively. These results show that FoNC is complementary to different reverse-denoising guidance strategies rather than being tied to a particular baseline. By combining representative anchors, target-consistent perturbations, and conservative candidate reversion, FoNC constructs more effective reverse-entry states while keeping the diffusion prior frozen.

\subsubsection{Cross-Architecture Generalization}
We evaluate the distilled datasets on ImageWoof using ConvNet-6, ResNetAP-10, and ResNet-18. As shown in Tab.~\ref{tab:cross_architecture}, MGD$^3$+FoNC achieves the best result in eight settings and improves MGD$^3$ by 2.2 percentage points on average, demonstrating consistent generalization across  different evaluation architectures.


\definecolor{DeltaBlue}{RGB}{0,0,255}
\definecolor{MainShade}{RGB}{243,243,243}

\providecommand{\foncgain}[1]{}
\renewcommand{\foncgain}[1]{%
  \kern0.03em%
  \raisebox{-0.10ex}{%
    {\fontsize{6}{6.3}\selectfont
     \normalfont\textcolor{DeltaBlue}{(#1)}}%
  }%
}


\begin{table}[t]
\centering
\begingroup

\fontsize{9}{10.0}\selectfont
\setlength{\tabcolsep}{2pt}
\renewcommand{\arraystretch}{1.03}
\setlength{\arrayrulewidth}{0.35pt}
\arrayrulecolor{black}

\dimen0=0.075\columnwidth

\dimen2=\dimexpr
  (\columnwidth
   -3\dimen0
   -10\tabcolsep
   -\arrayrulewidth)/3
\relax

\begin{tabular}{@{}
>{\centering\arraybackslash}m{\the\dimen0}
>{\centering\arraybackslash}m{\the\dimen0}
>{\centering\arraybackslash}m{\the\dimen0}
|
>{\centering\arraybackslash}m{\the\dimen2}
>{\centering\arraybackslash}m{\the\dimen2}
>{\centering\arraybackslash}m{\the\dimen2}
@{}}

\specialrule{0.08em}{0pt}{0.28ex}

LCA
& TPA
& PBF
& ImageNette
& ImageWoof
& ImageNet-100 \\

\specialrule{0.05em}{0.16ex}{0.16ex}

\foncxmark
& \foncxmark
& \foncxmark
& 66.1
& 40.0
& 25.3 \\

\fonccmark
& \foncxmark
& \foncxmark
& \mbox{66.8\foncgain{+0.7}}
& \mbox{40.9\foncgain{+0.9}}
& \mbox{26.3\foncgain{+1.0}} \\

\foncxmark
& \fonccmark
& \foncxmark
& \mbox{67.6\foncgain{+1.5}}
& \mbox{41.2\foncgain{+1.2}}
& \mbox{27.1\foncgain{+1.8}} \\

\fonccmark
& \fonccmark
& \foncxmark
& \mbox{67.9\foncgain{+1.8}}
& \mbox{41.6\foncgain{+1.6}}
& \mbox{27.9\foncgain{+2.6}} \\

\foncxmark
& \fonccmark
& \fonccmark
& \mbox{67.9\foncgain{+1.8}}
& \mbox{41.5\foncgain{+1.5}}
& \mbox{27.6\foncgain{+2.3}} \\

\rowcolor{MainShade}
\fonccmark
& \fonccmark
& \fonccmark
& \mbox{\textbf{68.4}\foncgain{+2.3}}
& \mbox{\textbf{42.0}\foncgain{+2.0}}
& \mbox{\textbf{28.3}\foncgain{+3.0}} \\

\specialrule{0.08em}{0.16ex}{0pt}

\end{tabular}

\caption{Ablation study of FoNC components.
Blue values in parentheses denote improvements over the MGD$^3$ baseline.}
\label{tab:component_ablation}

\endgroup
\end{table}


\begin{table}[t]
\centering
\begingroup

\fontsize{9}{10.0}\selectfont
\setlength{\tabcolsep}{2pt}
\renewcommand{\arraystretch}{1.03}
\setlength{\arrayrulewidth}{0.35pt}
\arrayrulecolor{black}

\dimen0=0.170\columnwidth

\dimen2=\dimexpr
  (\columnwidth
   -2\dimen0
   -8\tabcolsep
   -\arrayrulewidth)/3
\relax

\begin{tabular}{@{}
>{\centering\arraybackslash}m{\the\dimen0}
>{\centering\arraybackslash}m{\the\dimen0}
|
>{\centering\arraybackslash}m{\the\dimen2}
>{\centering\arraybackslash}m{\the\dimen2}
>{\centering\arraybackslash}m{\the\dimen2}
@{}}

\specialrule{0.08em}{0pt}{0.28ex}

Reliability
& Diversity
& IPC=10
& IPC=20
& IPC=50 \\

\specialrule{0.05em}{0.16ex}{0.16ex}

\foncxmark
& \foncxmark
& 67.9
& 72.1
& 80.8 \\

\fonccmark
& \foncxmark
& \mbox{68.1\foncgain{+0.2}}
& \mbox{72.5\foncgain{+0.4}}
& \mbox{81.3\foncgain{+0.5}} \\

\foncxmark
& \fonccmark
& \mbox{68.3\foncgain{+0.4}}
& \mbox{72.6\foncgain{+0.5}}
& \mbox{81.2\foncgain{+0.4}} \\

\rowcolor{MainShade}
\fonccmark
& \fonccmark
& \mbox{\textbf{68.4}\foncgain{+0.5}}
& \mbox{\textbf{72.9}\foncgain{+0.8}}
& \mbox{\textbf{81.6}\foncgain{+0.8}} \\

\specialrule{0.08em}{0.16ex}{0pt}

\end{tabular}

\caption{Ablation of the PBF filtering criteria. Blue values in parentheses denote gains over the
variant without PBF.}
\label{tab:pbf_ablation}

\endgroup
\end{table}

\begin{figure}[t]
    \centering
    \includegraphics[width=\columnwidth]{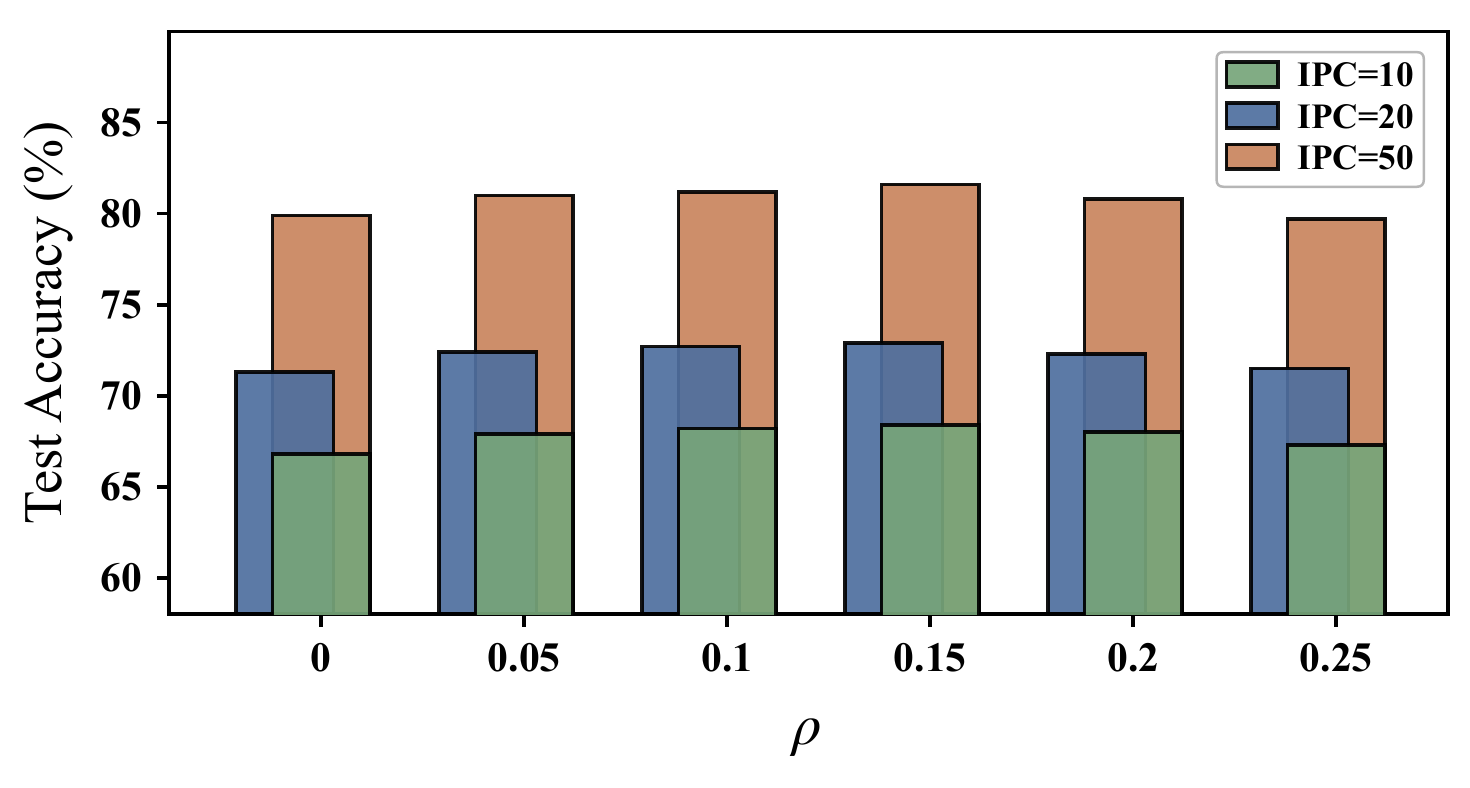}
    \caption{Sensitivity analysis of $\rho$ on ImageNette.
    Top-1 accuracy is reported under IPC=10, 20, and 50.}
    \label{fig:rho_sensitivity}
\end{figure}

\begin{figure}[t]
    \centering
    \includegraphics[width=\columnwidth]{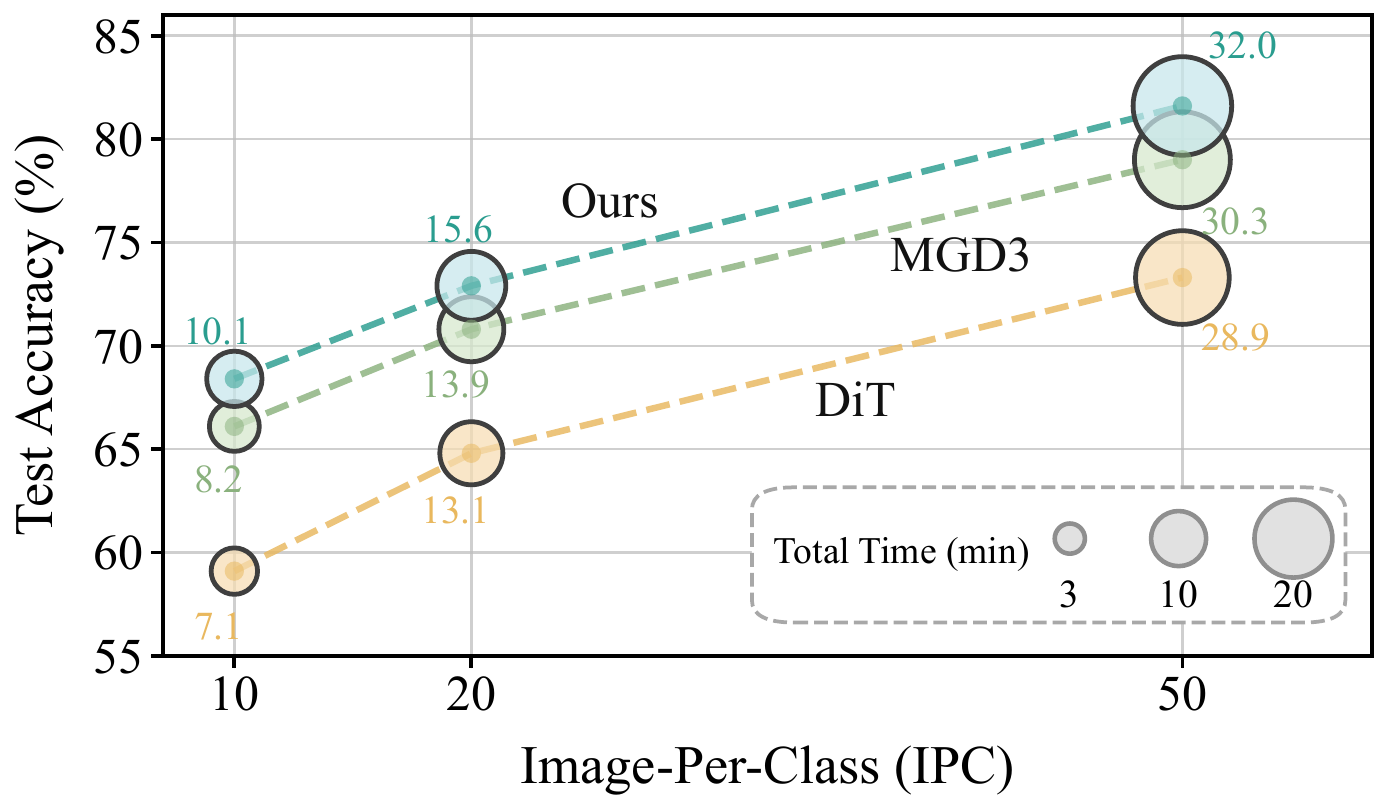}
    \caption{Top-1 accuracy vs. total generation time on ImageNette.
    Bubble size denotes the total time.}
    \label{fig:efficiency}
\end{figure}

\subsection{Ablation Study}

\subsubsection{Component Ablation}
We evaluate the contributions of LCA, TPA, and PBF under the MGD$^3$ setting at IPC$=10$. As shown in Tab.~\ref{tab:component_ablation}, both LCA and TPA individually improve the MGD$^3$ baseline, with TPA producing larger gains across the three datasets. Adding either LCA or PBF to TPA consistently improves performance across all three datasets, demonstrating the effectiveness of LCA in providing reliable clean anchors and PBF in filtering unreliable candidates. The complete FoNC achieves the best results across all datasets, improving the baseline by $2.3$, $2.0$, and $3.0$ percentage points, respectively, which confirms the complementary contributions of the three components.

\subsubsection{PBF Component Analysis}
We evaluate the reliability and diversity criteria of PBF on ImageNette under the MGD$^3$ setting. As shown in Tab.~\ref{tab:pbf_ablation}, either criterion improves the variant, while combining both achieves the best results, with gains of $0.5$, $0.8$, and $0.8$ percentage points, respectively. These results validate the two filtering criteria and show that their joint use better balances reliability and diversity.

\subsubsection{Sensitivity Analysis}
We analyze the sensitivity to the alignment strength $\rho$
in Eqn.~\ref{eq:tpa_mix}. As shown in Fig.~\ref{fig:rho_sensitivity}, performance
improves as $\rho$ increases to 0.15 and declines thereafter,
with gains of 1.6, 1.6, and 1.7 percentage points over
$\rho=0$, respectively. These results indicate that too small
a $\rho$ provides insufficient target-consistent calibration,
whereas too large a $\rho$ may deviate from the standard
diffusion trajectory. A moderate $\rho$ therefore achieves
the best balance, and we set $\rho=0.15$ by default.

\subsection{Computational Efficiency}
We compare the accuracy--efficiency trade-off of DiT,
MGD$^3$, and MGD$^3$+FoNC. As shown in Fig.~\ref{fig:efficiency},
MGD$^3$+FoNC consistently achieves the highest accuracy
while increasing the runtime by 1.8 minutes on average over
MGD$^3$ and approximately 2.9 minutes over DiT, indicating
that the additional anchor construction, forward calibration,
and preview filtering only introduce limited overhead while
providing consistent gains in downstream utility.

\section{Conclusion}
This work revisits forward noising in training-free  diffusion-based dataset distillation and shows that the perturbation policy directly affects the class-relevant structure available to the frozen denoiser. Based on this finding, we propose FoNC, where LCA selects cluster-centered latent anchors, TPA injects stable class-consistent directions while preserving the Gaussian noise scale, and PBF uses one-step previews to retain reliable candidates and maintain class-block diversity. Experiments across three ImageNet subsets show that FoNC improves multiple reverse-denoising baselines and achieves state-of-the-art performance among diffusion methods, establishing forward noising as an effective complement to denoising guidance in training-free diffusion-based DD. Limitations and future work are provided in Appendix~E.

\clearpage

\section*{Acknowledgments}
This work was supported by the National Natural Science
Foundation of China (Grant Nos. 62601135 and 62602094)
and the Fundamental Research Funds for the Central
Universities (Grant No. ZYGX2026J033).

\bibliography{aaai2027}


\end{document}